\documentclass[10pt,twocolumn,letterpaper]{article}
\usepackage[pagenumbers]{cvpr}
\usepackage{fancyvrb}
\definecolor{cvprblue}{rgb}{0.21,0.49,0.74}
\usepackage[breaklinks,colorlinks,allcolors=cvprblue]{hyperref}
\hypersetup{pdftitle={ByteHand: How Many Bytes Do We Need for 2D Hand Pose Estimation?},pdfauthor={Daniel Sungho Jung and Kyoung Mu Lee}}
\title{ByteHand: How Many Bytes Do We Need for 2D Hand Pose Estimation?}
\author{Daniel Sungho Jung$^{1}$ \hskip1.6em Kyoung Mu Lee$^{1,2}$ \\
$^{1}$IPAI, $^{2}$Dept. of ECE \& ASRI, Seoul National University, Korea \\
{\tt\small \{dqj5182, kyoungmu\}@snu.ac.kr}}
\begin{document}
\maketitle
\begin{abstract}
Hand pose estimation enables users to interact with wearable devices such as smart glasses through gestures. As more vision tasks run locally on these devices, the storage available to each task becomes limited. While compact networks reduce the number of learned parameters, the space required to decode the weights and compute a prediction can itself account for a substantial fraction of a small model. We propose ByteHand, a method for 2D hand pose estimation from a single $64\times64$ RGB hand image. ByteHand predicts 21 joint locations under a shared storage budget for code and weights. To represent many hand orientations with few parameters, we reuse each appearance filter across rotations and reflections through circular correlation. We then score fingers individually and refine joint locations in local bone coordinates. On FreiHAND, PCK@0.1 measures the percentage of joints localized within 10\% of the crop width. ByteHand scores 33.07\% in 1,017 bytes and 55.44\% in 16,374 bytes.
\end{abstract}

\section{Introduction}
Wearable devices can use hand pose to interpret gestures without a handheld controller. On smart glasses, for example, a pinch can select an item on the display. The device must distinguish the thumb from the index finger just as their tips come together. A landmark estimator that runs locally shares storage with other vision models and the software that runs them. How much storage do the parameters and inference code require?

\begin{figure}[t]
\centering
\includegraphics[width=\linewidth]{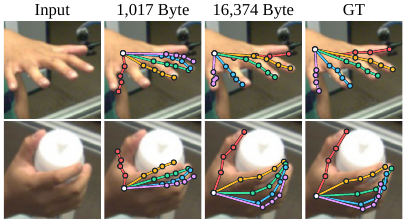}
\caption{\textbf{ByteHand on FreiHAND~\cite{free}.} With just 1,017 bytes for both code and weights, ByteHand predicts 21 joint locations from a single RGB image. At 16,374 bytes, it captures spread fingers (top) and a grasp (bottom).}
\label{fig:teaser}
\end{figure}

Many pose estimators learn distinct image features for each joint. A heatmap head can devote a channel to every landmark, with a deep network supplying the context needed to tell them apart~\cite{cpm,hour,hr,xu2022vitpose}. We ask what happens when the entire predictor has about as many bytes as the image it processes. At one byte per weight, even a single dense layer from a $16\!\times\!16$ grayscale thumbnail to 42 coordinates would occupy 10,752 bytes before accounting for biases or code.

Our starting point is Cranmer's 154-byte MNIST classifier~\cite{cranmer2026mnist}. It packs the numerical operations and learned constants into the same piece of Python source. For a hand, the output itself poses a storage problem. Each extra orientation would cost another 21 points.

We exploit two regularities. First, an in-plane rotation shifts the appearance around a circle centered on the hand. A single stored filter can therefore score many rotations, each with a known action on the output coordinates. Second, a finger carries its own local coordinate system. A patch displaced along the direction of a bone has a consistent anatomical interpretation across orientations. Shared filters can thus refine many poses.

Our 1~KB model averages whole-hand predictions. This saves space, but a template may fit the palm and still place the thumb on the wrong finger. The 16~KB model can draw each finger from a different template and refine its joints using nearby pixels. We call the final model \emph{SpanVote} because it checks whether the predicted span between the thumb and little fingertips collapses as it combines estimates from transformed copies of the input.

To distinguish errors in position from errors in identity, we measure how many joints we could recover by relabeling fingers alone. We also test transfer to COCO-WholeBody~\cite{whole}, where SpanVote reaches 29.65\% PCK@0.1. Reusing code saves storage but still incurs computation. CPU latency rises from 1.09~ms for the 1~KB model to 1.91~s for SpanVote. Latency on wearables remains untested.

\section{Related Work}
\par\addvspace{5pt}\noindent\textbf{Hand localization.}\enspace Monocular hand reconstruction often begins with 2D evidence for the joints~\cite{rgb,free,inter}. In a full image the system must also find the hand and choose a scale. MediaPipe Hands~\cite{mp} separates palm detection from landmark prediction, while whole-body estimators~\cite{whole} must resolve small hands alongside much larger body parts. We isolate landmark prediction by supplying a square crop. This choice removes the cost of finding the hand and supplies a strong prior on its extent. We measure the effect of breaking the centering assumption in Sec.~\ref{sec:errors}.

\par\addvspace{5pt}\noindent\textbf{Representing a pose.}\enspace Direct regression~\cite{deep} provides an economical output representation. Heatmaps~\cite{cpm,hour,hr} preserve alternative locations until late in the computation. Coordinate classification, as used in RTMPose~\cite{rtm}, separates the two axes. We retain alternatives in the space of complete hands. A candidate carries a correspondence between landmarks even when several fingers occupy the same region. We relax that correspondence across fingers before making a local correction. Inspired by shape-indexed features in face alignment~\cite{align}, we align local measurements with the projected parent bone.

\par\addvspace{5pt}\noindent\textbf{Fingertip localization.}\enspace A small error in the estimated direction of a finger can displace its tip while leaving the base nearly unchanged. Averaging over all 21 joints can obscure this error. We therefore report fingertip PCK@0.1 separately and examine how it varies with finger curvature in the image.

\par\addvspace{5pt}\noindent\textbf{Model size and storage costs.}\enspace Mobile architectures reduce computation through factorized operators~\cite{mobile,lite}. Hardware-aware approaches jointly optimize the model and runtime under memory constraints~\cite{mcu}. Pruning and entropy coding reduce stored weights~\cite{compress}, while low-precision networks constrain the representable values~\cite{xnor,tern,quant}. Our filters use three values, $-1$, $0$ and $1$. Their storage savings depend on decoder size. If a custom decoder saves 100 bytes of weights and needs 120 bytes of code, the compressed model is larger by our measure.

Cranmer~\cite{cranmer2026mnist} reports 95\% MNIST accuracy in 154 bytes using Python, printable characters, and NumPy~\cite{harris2020array}. We adopt the convention of counting source and weights together. Moving from one class label to a set of named points raises a separate issue. Rotating an input digit may change its class, whereas rotating a hand gives a precise prescription for transforming all 21 outputs.

\section{ByteHand}
\label{sec:method}
\subsection{Problem formulation and byte budget}
ByteHand maps a single $64\times64$ RGB hand image $I$ to 21 joint locations. Its red, green and blue channels $R,G,B$ have 8-bit values. We count every byte of the Python file, including imports, whitespace, constants and decoding tables. No separate checkpoint is allowed. The interpreter, NumPy and crop extraction are shared and excluded. We use $1~\mathrm{KB}=1{,}024$ bytes.

For joint $j$, let $x_j$ and $y_j$ measure distance rightward and downward from the top left, in units of crop width. The complex coordinate $z_j=(x_j-0.5)+\mathrm{i}(y_j-0.5)$ places the origin at the center. Here $\mathrm{i}^2=-1$ and $|z_j-z_\ell|$ is the distance between joints $j$ and $\ell$. The wrist is $j=0$. Finger $f=1,\ldots,5$ runs from thumb to little finger and contains joints $4f-3$ through $4f$ from base to tip. We focus on the 16~KB model. Section~\ref{sec:repr} also describes the 1~KB variant (Algorithm~1), with code and training details in Sec.~\ref{sec:small}.

\subsection{Hand pose representation}\label{sec:repr}
\paragraph{Circular image features.}
An in-plane hand rotation shifts the color and edge samples along each ring. Lower exposure weakens gradients, so a fixed edge threshold can miss a finger contour. We therefore multiply $R,G,B$ by $\max(1,99/(1+\mu_I))$, where $\mu_I$ is the mean over all pixels and channels. This scales up dim crops and leaves brighter ones unchanged.

For the resulting intensity $Y=2R+3G+2B$, the partial derivatives $\partial_x Y$ and $\partial_y Y$ measure horizontal and vertical changes per pixel. We use centered differences except at the boundary, where we use one-sided differences. The complex gradient $g=\partial_x Y+\mathrm{i}\partial_y Y$ has squared magnitude $t=|g|^2$, our measure of edge strength.

We pool $4\times4$ blocks on a $16\times16$ grid with weights $1+t/(t+70^2)$ to emphasize edges. Each ring of radius $r=1,\ldots,6$ cells has 32 samples at angles $\theta_k=2\pi(k+1/2)/32$, $k=0,\ldots,31$. Let $\langle\cdot\rangle_{r,k}$ denote the nearest cell's weighted mean. We pool color differences $2(R-G)$ and $R-B$ and the edge signal $100\mathbf{1}[t>70^2]$, where the indicator is one if the test holds and zero otherwise. At sample $(r,k)$ the complex response $u(r,k)$ encodes local gradient orientation relative to the ring radius,
\begin{equation}
  u(r,k)=100e^{-2\mathrm{i}\theta_k}
  \left\langle\frac{g^2}{t+70^2}\right\rangle_{r,k}.
\end{equation}
Squaring $g$ doubles its angle so opposite gradients agree. The phase factor $e^{-2\mathrm{i}\theta_k}$ subtracts twice the radial angle. The factor 100 sets the response scale. The real and imaginary parts of $u$ supply two channels. A linear map adds intensity and contrast to the first four channels. Centering each row over angles gives the descriptor $X\in\mathbb R^{30\times32}$.

\paragraph{Pose bank search.}
Each stored template $m$ pairs a pose $P_m\in\mathbb C^{21}$ with a ternary filter $A_m\in\{-1,0,1\}^{30\times8}$. To score all circular shifts at once, we correlate along the angular axis. Hats denote Fourier transforms and the superscript $\ast$ denotes complex conjugation. For frequency $h=0,\ldots,4$ the circular correlation~\cite{corr} has spectrum
\begin{equation}
 \hat H_{mh}=\sum_{c=1}^{30}\hat X_{ch}\,\hat A_{mch}^{\ast}.
 \label{eq:corr}
\end{equation}
Here $c$ indexes feature rows and $\hat H_{mh}$ is the correlation coefficient at frequency $h$. We zero the remaining positive frequencies and apply a 32-point inverse real Fourier transform to obtain the responses $H_{mk}$. We also evaluate a reflected entry by conjugating the pose coordinates, reversing angular direction and changing the sign of the imaginary orientation channel. Each response at $k$ proposes the rotated coordinates $e^{\mathrm{i}\theta_k}P_m$ for that entry. The 71 templates yield $71\times2\times32=4{,}544$ hypotheses. We keep the top 128 for finger-level scoring.

\begin{figure}[t]
\hrule\smallskip
\textbf{Algorithm 1}\quad ByteHand in 1,017 bytes
\smallskip\hrule\smallskip
\small
\begin{tabular}{@{}r@{\enspace}l@{}}
 & \textbf{Input} \enspace A $64\times64$ RGB hand image\\
 & \textbf{Output} \enspace 21 normalized joint coordinates\\[2pt]
1 & $\omega_k\gets\exp(2\pi\mathrm{i}(k+1/2)/64)$, $k=0,\ldots,63$\\
2 & $g\gets(\partial_x+\mathrm{i}\partial_y)(2R+3G+2B)$\\
3 & \textbf{for} $r\in\{3,4,5,6\}$ \textbf{do}\\
4 & \quad $X_r\gets$ sample four channels at $r \omega_k$ for all $k$\\
5 & \quad $X_r\gets30\tanh((X_r-\mathrm{rowmean}(X_r))/30)$\\
6 & Stack rings $3$ to $6$ within each channel to form $X$\\
7 & Decode five triples $(F_m,\beta_m,U_m)$ and reflect each\\
8 & \textbf{for} each of the ten triples \textbf{do}\\
9 & \quad $H_m\gets\mathrm{CircularCorrelation}(X,F_m)$\\
10 & \textbf{for} each pose $m$ and rotation $k$ \textbf{do}\\
11 & \quad $S_{mk}\gets0.6(H_{mk}-\max H)/(1+\mathrm{std}(X))$\\
12 & \quad $\eta_{mk}\gets\exp(S_{mk}+\operatorname{Im}(\beta_m \omega_k)/12)$\\
13 & \textbf{return} $\operatorname{xy}(\sum_{m,k}\eta_{mk}\omega_k U_m/(80\sum_{m,k}\eta_{mk}))$\\
\end{tabular}
\smallskip\hrule
\end{figure}

\paragraph{The 1 KB model.}
Under 1~KB, we average whole poses without finger refinement. Algorithm~1 uses unscaled RGB values and samples 64 directions $\omega_k$ per ring. Each $X_r\in\mathbb R^{4\times64}$ contains the edge indicator, red--green contrast and both orientation components (Fig.~\ref{fig:code}). After angular centering and the nonlinearity in line 5, we group the rows of $X\in\mathbb R^{16\times64}$ by channel, then by increasing radius. Each triple stores a ternary filter $F_m\in\{-1,0,1\}^{16\times8}$, a complex orientation coefficient $\beta_m$ and a pose $U_m\in\mathbb C^{21}$ in units of $1/80$ crop width. Equation~\eqref{eq:corr} now sums over 16 rows. Line 11 normalizes each score $H_{mk}$ to $S_{mk}$ using the global maximum of $H$ and standard deviation of $X$. The imaginary part of $\beta_m\omega_k$ biases the weight $\eta_{mk}$ for the entire rotated pose. For each joint, $\operatorname{xy}(z)=(0.5+\operatorname{Re}z,0.5+\operatorname{Im}z)$ returns $(x,y)$.

\subsection{Finger-level pose estimation}
\paragraph{Finger and gap evidence.}
In the 16 KB model, we reindex the retained hypotheses by $m=1,\ldots,128$. Each has a separate score for each finger, so a poor thumb match need not suppress the other fingers. To compare fingers across orientations, we align one axis with the wrist and middle finger base. The thumb and little finger determine the sign of the other axis. We sample nine sites around each joint in this frame. At each site we measure color, gradient energy, and the two components of both the gradient and its square. Each finger requires a dot product of length $4\times9\times6=216$.

Strong edges alone can place adjacent fingers on the same digit. We therefore also score the gaps between fingers. We sample five points across each of five cross sections between neighboring chains. At each section we measure mean red--green contrast, minimum and maximum brightness and the ranges of both signals. A linear score for each gap contributes to both adjacent fingers.

Let $s_m\in\mathbb R^5$ collect these scores. For hypothesis $m$ with entry $a$ and angle $\theta=\theta_k$, the normalized response is $\tilde H_m=H_{ak}/[1.88567(1+\mathrm{std}(X))]$. The logit $Q_{mf}$ and weight $w_{mf}$ are
\begin{align}
 Q_{mf}&=(s_m^\top L)_f+\alpha_f\tilde H_m+b_m(\theta),\\
 w_{mf}&=\frac{\exp(Q_{mf})}{\sum_{n=1}^{128}\exp(Q_{nf})}.
\end{align}
Here $\top$ denotes transpose and $n$ indexes hypotheses. The learned matrix $L\in\mathbb R^{5\times5}$ mixes finger scores and $\alpha_f$ weights the pose response for finger $f$. The orientation prior $b_m(\theta)$ combines $1,\sin\theta,\cos\theta$ and $\cos(2\theta)$ with coefficients specific to the template and reflection. All four joints on finger $f$ inherit $w_{mf}$. The wrist uses their mean.

\paragraph{Joint consistency within each finger.}
Write $P_{mj}$ for joint $j$ of the transformed candidate and $W_{mj}$ for its inherited weight. The weighted mean $\mu_j=\sum_m W_{mj}P_{mj}$ can fall between fingers, while the top candidate $M_j=P_{\arg\max_m W_{mj},j}$ can switch abruptly near ties. In the first pass we initialize $z_j=(\mu_j+M_j)/2$. We compute the disagreement penalty $d_{mj}$ and update $z_j$ twice
\begin{align}
 d_{mj}&=\sum_{\ell\in C(j)} K_{\ell j}|P_{m\ell}-z_\ell|^2,\\
 z_j&\leftarrow
 \frac{\sum_m W_{mj}\exp(-d_{mj})P_{mj}}
      {\sum_m W_{mj}\exp(-d_{mj})}.
 \label{eq:chain}
\end{align}
$C(j)$ contains the four joints of the finger. We index the shared $4\times4$ matrix $K$ by positions along that finger. For the wrist, $C(0)=\{0\}$ and $K_{00}=21$. A candidate can now lose weight at the tip because its proximal joints disagree with the current estimate.

\subsection{Local joint refinement}
Equation~\eqref{eq:chain} confines each joint to the convex hull of the proposals. Local image evidence lets us move beyond this hull, for instance at a bent finger.

Let $D_j$ be the unit complex direction from the parent to joint $j$, using the wrist as parent of every base. For the wrist we point to the middle finger base. We sample a $6\times7$ patch at $z_j+D_j(a+\mathrm{i}b)/20$, with longitudinal offset $a\in\{-3,\ldots,3\}$ and transverse offset $b\in\{\pm0.5,\pm1.5,\pm2.5\}$.
Bilinear sampling on a $32\times32$ grid yields eight channels per site, including color similarity to the central region of the crop. We express gradients in the bone frame. Mirroring across the bone changes the sign of the transverse components. This gives both halves of the patch from just $3\times7\times8$ complex coefficients per filter. There are nine filters, one for the wrist, three shared across the nonterminal joints of each finger and five for the distinct tips.

We rotate each predicted offset by $D_j$, mix all 21 offsets with a learned matrix and add a residual toward the initial estimate. We repeat this operation four times, updating the bone frames. To check the local updates against evidence across the crop, we score a $16\times16$ lattice with six maps. Five maps correspond to the wrist and successive chain positions. We subtract $40|z_j-\xi|^2$ from the score at lattice site $\xi$ and compute a soft weighted centroid. A linear correction mixes these residuals and the wrist and tip coordinates. The tip map uses a tighter penalty of $180|z_j-\xi|^2$.

\subsection{Pose fusion across image transformations}
\label{sec:fusion}
A small displacement can change which cells a ring samples. We combine predictions from transformed copies of the same image. In pass $k\in\{1,2,3\}$, the map from copy $v$ back to the input is
\begin{equation}
 T_v(z)=(a+\mathrm{i}b)z+\delta_v/64.
\end{equation}
Here $z$ is a centered joint coordinate in copy $v$. The magnitude and angle of $a+\mathrm{i}b$ set scale and rotation. We use $a\in\{1,15/16,17/16\}$ and $b\in\{0,3/32,-3/32\}$. The translation $\delta_v$ in pixels is zero or one of four diagonal offsets $\pm s_k\pm\mathrm{i}s_k$. The 45 combinations per pass use step sizes $(s_1,s_2,s_3)=(2,3,4)$. To favor the hand over the background, copies with $b<0$ give more weight to pixels whose color resembles that of the central $24\times24$ region.

\paragraph{Joint-wise consensus.}
Let $Z_{vj}$ denote joint $j$ mapped back by $T_v$. Its agreement $A_{vj}$ with the $V=45k$ predictions indexed by $u$ is
\begin{equation}
 A_{vj}=\frac{1}{V}\sum_{u=1}^{V}
            \exp(-30|Z_{vj}-Z_{uj}|^2).
\end{equation}
A learned score $q_{vj}$ combines this agreement with proposal concentration, correction distance, patch responses and palm geometry. It also penalizes departures from the expected crop center and span of 0.8. Let $\nu_j=\sum_v Z_{vj}/V$ be the mean prediction. In passes one and two, we initialize the fused position $p_j=\nu_j$ and iterate
\begin{equation}
 p_j\leftarrow\sum_v Z_{vj}\,
 \mathrm{softmax}_v\!\left(0.99q_{vj}-\lambda|Z_{vj}-p_j|^2\right)
 \label{eq:fuse}
\end{equation}
using successive penalties $\lambda=8,10,20,50,97,66$. Softmax over $v$ normalizes each mean-shift update~\cite{shift}.

\paragraph{Initialization from the previous pass.}
Let $p^{(k)}$ be the fused pose after pass $k$ and $T_v^{-1}$ the inverse map to copy $v$. For each transformed image in passes two and three, we initialize Eq.~\eqref{eq:chain} at $(M_j+T_v^{-1}(p_j^{(k-1)}))/2$. Stopping after two passes gives StrideFit.

\paragraph{Distance penalty in the final vote.}
When fingers overlap, the mean can fall between them. We bias the third pass toward the preceding consensus by setting $p_j=0.31\nu_j+0.69p_j^{(2)}$. The adjusted score $q_{vj}^\prime$ in Eq.~\eqref{eq:fuse} is
\begin{equation}
\begin{split}
 q'_{vj}={}&0.60q_{vj}+0.49\,\mathbf{1}[v>45]\\
 &-1.71\min\{0.04,|Z_{vj}-p_j^{(2)}|^2\}.
\end{split}
\end{equation}
With images numbered from one in pass order, $\mathbf{1}[v>45]$ selects later passes. Capping the penalty lets distant proposals retain weight if their image evidence is strong. We call this three-pass estimator AnchorVote.

\paragraph{Fingertip span check.}
Several fingers can converge on the same edge. To detect this failure, SpanVote measures the span $d(p)=|p_4-p_{20}|$ between the thumb and little fingertips. If $d(p^{(3)})<0.04d(p^{(1)})$, we return the first pose. Otherwise we keep $p^{(3)}$. This accommodates hands that already appear closed.

\subsection{Parameter compression and byte allocation}
Four ternary weights have $3^4=81$ combinations and fit in one symbol. The bank of $71\times30\times8$ entries becomes 4,260 symbols. We store wrist coordinates separately and difference the other points along bones and across fingers. For 17 poses a sign change aligns the differences before subtracting a common 40-coordinate reference. Cumulative sums recover coordinates in units of $1/80$ crop width.

To exploit unequal symbol frequencies, we compress two integer streams with static asymmetric numeral coding~\cite{ans}. We store the states in base 92 and include both frequency tables and the inverse mapping. Byte literals account for 11,361 bytes and the decoder and remaining source for 5,013 bytes.

\begin{table*}[t]
\centering
\caption{\textbf{Comparison under equal source budgets.} At each cap, we select by validation PCK@0.1 separately from 233 ByteHand exports and 51 baselines across eight families (Sec.~\ref{sec:baselines}). Gain is the difference in FreiHAND~\cite{free} PCK@0.1 in percentage points. We also evaluate the selected files on COCO-WholeBody~\cite{whole}.}
\label{tab:matched}
\small
\begin{tabular*}{\linewidth}{@{\extracolsep{\fill}}rlrrrrrrr@{}}
\toprule
 & &\multicolumn{2}{c}{File size (Byte)} &\multicolumn{3}{c}{FreiHAND (\%)}&\multicolumn{2}{c}{COCO (\%)}\\
\cmidrule(lr){3-4}\cmidrule(lr){5-7}\cmidrule(l){8-9}
Cap (Byte)& Reference & Ours & Ref. & Ours & Ref. & Gain & Ours & Ref.\\
\midrule
256 & Mean & 255 & 124 & 14.90 & 10.66 & +4.24 & 9.73 & 8.73\\
512 & PCA & 504 & 507 & 22.89 & 12.00 & +10.89 & 14.65 & 9.01\\
1,024 & MLP-4 & 993 & 760 & 29.79 & 13.54 & +16.25 & 19.69 & 9.52\\
2,048 & MLP-16 & 1,990 & 2,035 & 32.76 & 15.66 & +17.10 & 21.25 & 10.28\\
4,096 & MLP-32 & 3,969 & 3,730 & 37.40 & 16.75 & +20.65 & 23.64 & 10.61\\
8,192 & MLP-64 & 7,912 & 7,122 & 39.82 & 17.10 & +22.72 & 24.30 & 10.91\\
16,384 & MLP-128 & 16,356 & 13,908 & 44.71 & 18.62 & +26.09 & 26.10 & 10.99\\
\bottomrule
\end{tabular*}
\end{table*}

\section{Experiments}
\subsection{Datasets and protocol}
\paragraph{FreiHAND.}
To obtain 2D targets, we project the 3D joints in FreiHAND v2~\cite{free} with the provided camera intrinsics. The square crop is centered on the joint bounds and has side length 1.25 times their larger dimension. We resample bilinearly. Of 32,560 training pose IDs, we hold out 3,256 with seed 42, grouping the four appearances of each ID. This gives 117,216 training and 13,024 validation images. We have not verified subject separation in this internal split. We evaluate on all 3,960 images in the annotated evaluation archive. These are crop-based 2D measurements, separate from the official 3D benchmark.

\paragraph{COCO-WholeBody.}
To test transfer without refitting, we evaluate the same files on 3,956 valid hands from 1,568 validation images~\cite{whole}. We center each square on the supplied hand box, apply the same expansion factor, and preserve the original orientation of both hands. The 82,749 labeled joints include occluded landmarks with positive visibility flags. This evaluation changes both the image distribution and the box definition. Earlier development experiments also examined COCO training and internal validation data.

\paragraph{Metrics.}
Hand crops vary in size before resizing. To use the same relative tolerance for each hand, we divide the Euclidean distance from a predicted joint to its ground truth by the side length of the square crop. A joint is correct if this normalized error $e$ is at most $\tau$. The percentage of correct keypoints is $\mathrm{PCK}@\tau=100\,\Pr(e\leq\tau)$. At $\tau=0.1$ the tolerance is 6.4 pixels on the $64\times64$ input. Tip PCK@0.1 uses the last joint of each chain. Endpoint error (EPE) is the mean distance in original image pixels. For paired comparisons we draw 5,000 bootstrap samples of images with replacement, keeping all associated hands and joints together. Intervals condition on the fitted models.

\subsection{Fitting and model selection}
\paragraph{Training.}
We train in stages and evaluate the exported NumPy code. We begin with 96 templates and discard 25 that never enter the top 128 on training images. We refit the 71 ternary filters for eight epochs on all 117,216 training crops with fixed poses. A soft target rewards candidates for joint proximity and the projected order of the thumb and little finger (Sec.~\ref{sec:examples}). With the shortlist fixed, we calibrate joint scores using the soft miss indicator $m(e)=\sigma((e-0.1)/0.016)$. Here $\sigma$ is the logistic sigmoid. Let $\mathbb E_J$ and $\mathbb E_T$ denote empirical means over all 21 joints and the five fingertips, respectively. The base loss for joint calibration is
\begin{equation}
 \label{eq:calibration}\mathcal L=\mathbb E_J[m(e)+0.2e]+0.5\,\mathbb E_T[m(e)]
 +0.035\,\mathcal L_{\rm pair}.
\end{equation}
To discourage swaps, we ask each predicted tip $i$ to lie closer to its own target than to any other tip $j$. Let $d_{ij}$ be the distance from prediction $i$ to target $j$ and $s_{ij}$ the distance between the targets. We define $\mathcal L_{\rm pair}$ as the mean over all 25 ordered pairs of the penalty
\begin{equation}
 w_{ij}^{\rm tip}\,\mathrm{softplus}
 \left(\frac{d_{ii}-d_{ij}+\Delta_{ij}}{0.04}\right).
\end{equation}
For nearby targets we reduce both the weight $w_{ij}^{\rm tip}=\min(1,10s_{ij})$ and the margin $\Delta_{ij}=\min(0.4s_{ij},0.065)$. Here $\mathrm{softplus}(x)=\log(1+\exp(x))$.

We calibrate scores on 16,384 training poses for ten epochs. We then refit local corrections on one fixed random transformation per image with Adam~\cite{kingma2015adam} for six epochs (batch size 256, cosine decay). We add 0.22 times the pre-correction loss and penalize large integer codes. To simulate quantization, we interpolate each weight $w$ toward its rounded value as $w+\rho(\mathrm{round}(w)-w)$, increasing $\rho$ from zero to one over four epochs with straight-through gradients. We fit the final vote on 8,192 poses for six epochs with Adam and round its four coefficients to hundredths. Section~\ref{sec:losses} details the stage-specific objectives.

\paragraph{Selection.}
We use all validation poses for the initial budget comparison. For later models we select on 2,048 poses and reserve 1,208 for reporting, using one appearance per pose. We test 24 voting rules against StrideFit. Eligible models fit in 16~KB, gain at least 0.30 points and preserve fingertip PCK@0.1. In a mutual exchange each tip falls within tolerance of the other target but outside its own. Within 0.10 points of the best eligible score we prefer fewer exchanges, then higher accuracy on bent fingers (Sec.~\ref{sec:errors}), then fewer bytes. Inspection of evaluation image 3061 motivated the span check. This makes its evaluation retrospective even though the threshold was fit on training poses (Sec.~\ref{sec:examples}).

\subsection{Accuracy under storage constraints}
Table~\ref{tab:matched} isolates the storage budget by applying the same cap to ByteHand and eight baseline families. At 16~KB the best baseline is a multilayer perceptron (MLP) with 128 hidden units. Even after pooling to an $8\times8$ red--green contrast map, the input layer alone needs 8,192 weights. The MLP scores 18.62\% versus 44.71\% for the best initial ByteHand model. Training effort and latency vary.

\begin{table}[t]
\centering
\caption{\textbf{ByteHand variants and larger references.} FH and Tips report joint and fingertip PCK@0.1 on FreiHAND~\cite{free}. COCO covers all labeled hand joints in COCO-WholeBody~\cite{whole}. Time is CPU latency per crop. Section~\ref{sec:variants} describes the ByteHand variants. RTMPose Hand5 includes FreiHAND in its training sources.}
\label{tab:main}
\small\setlength{\tabcolsep}{2pt}
\begin{tabular*}{\linewidth}{@{\extracolsep{\fill}}lrrrrr@{}}
\toprule
Method & Byte & ms & FH & Tips & COCO\\
\midrule
Rotated pose &256&0.35&15.89&8.86&10.13\\
Reflected pose &503&0.69&23.56&14.84&16.62\\
Five poses &1,017&1.09&33.07&23.77&21.22\\
Pose bank &2,026&1.33&37.03&27.67&22.38\\
Ring bank (34) &4,070&30.29&40.79&30.00&24.54\\
Ring bank (61) &8,064&76.35&43.32&31.93&25.34\\
GridFit &16,305&714&54.66&47.21&28.84\\
Feedback &16,315&1,423&54.73&47.41&\textbf{29.81}\\
StrideFit &16,381&1,309&54.96&47.56&29.11\\
AnchorVote &16,352&1,921&\textbf{55.44}&\textbf{47.99}&29.67\\
\textbf{SpanVote (Ours)} &16,374&1,910&\textbf{55.44}&47.96&29.65\\
\midrule
ViTPose-B~\cite{xu2022vitpose}&---&---&64.34&60.12&43.69\\
RTMPose-M~\cite{rtm}&---&---&82.39&82.83&69.34\\
\bottomrule
\end{tabular*}
\end{table}

Table~\ref{tab:main} adds later models at each budget. SpanVote improves on the 61-pose bank by 12.12 points overall and 16.03 at the tips. AnchorVote and SpanVote tie at two decimals with 46,106 and 46,108 correct joints.

\begin{figure*}[t]
\centering
\includegraphics[width=\linewidth]{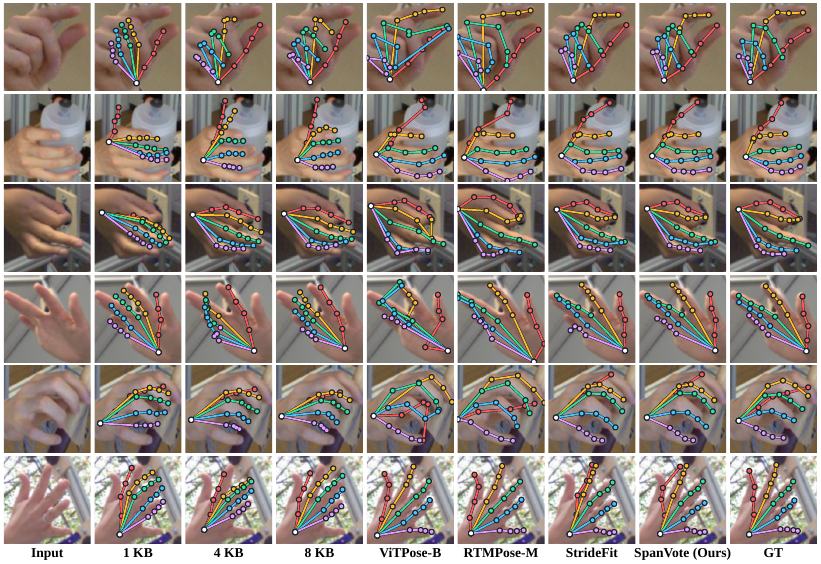}
\caption{\textbf{Cases favoring SpanVote on FreiHAND~\cite{free}.} We selected six of the 23 images (out of 3,960) where SpanVote gets at least 19 joints correct and outperforms all six alternatives shown, including StrideFit. From thumb to little finger the colors are red, orange, green, blue, and purple. We show higher-resolution crops for legibility. All methods start from the same $64\times64$ RGB hand image. ViTPose-B uses a $192\times192$ resize with 32 pixels of padding above and below. See Table~\ref{tab:main} for the overall ranking and Fig.~\ref{fig:random} for a random sample.}
\label{fig:qual}
\end{figure*}

We also test two larger models without a byte cap. We use the InterHand2.6M~\cite{inter} ViTPose-B checkpoint with flip averaging. We enlarge the same input to $192\times192$ and pad vertically to $256\times192$. RTMPose-M uses a $256\times256$ resize. Neither receives additional image detail. ViTPose-B leads SpanVote by 8.89 points on FreiHAND and 14.04 on COCO. In the first row of Fig.~\ref{fig:qual}, SpanVote locates 20 joints, StrideFit 16, ViTPose-B 17 and RTMPose-M 14.

\subsection{Ablation of the final vote}
\begin{table}[t]
\centering
\caption{\textbf{Final vote on the FreiHAND~\cite{free} validation set.} We report PCK@0.1 on 2,048 selection poses (Sel.) and the other 1,208 poses. Tips and the count of hands with mutual tip exchanges (Ex.) use the selection set. $V$ is the number of predictions per input image. See Sec.~\ref{sec:variants} for the voting rules.}
\label{tab:views}
\small\setlength{\tabcolsep}{2pt}
\begin{tabular*}{\linewidth}{@{\extracolsep{\fill}}lrrrrr@{}}
\toprule
Method & $V$ & Sel. & Tips & Ex. & Other\\
\midrule
StrideFit &90&60.95&51.68&91&61.60\\
Agreement &90&61.17&51.89&85&61.76\\
Quadratic penalty &135&61.26&52.04&90&61.64\\
AnchorVote &135&61.27&51.92&89&61.74\\
\textbf{SpanVote (Ours)} &135&61.28&51.94&89&61.74\\
\bottomrule
\end{tabular*}
\end{table}

We first test whether changing the vote alone improves StrideFit (Table~\ref{tab:views}). Agreement rewards predictions near the other 89 estimates. It gains 0.22 points, below our selection threshold. Adding a third pass allows us to penalize deviations from the second pose. Both the quadratic and capped penalties qualify. AnchorVote gives one fewer exchange. Its training loss also differs.

On FreiHAND, SpanVote recovers 1,349 joints missed by StrideFit and loses 947. The gain is 0.48 points (paired 95\% interval $[0.34,0.62]$) overall and 0.40 $[0.17,0.63]$ at the fingertips. Exchanges affect 254 hands, up from 252. COCO PCK@0.1 improves by 0.54 points.

\paragraph{Effect of the span check.}
AnchorVote accounts for 400 of the 402 additional correct joints. The span check changes 13 poses (Fig.~\ref{fig:span}). Four improve, six deteriorate and three retain their score. The check recovers six joints on image 3061, which motivated it. Across the remaining images it costs four correct joints. These data provide little evidence that the fallback generalizes.

\paragraph{Cost.}
Despite its size, SpanVote evaluates $135\times4{,}544=613{,}440$ angular scores per crop. We time seven groups of three crops after three warm-ups. Median latency is 1,910 ms, with 81.5 MB peak process memory. In isolation it opens no files after importing NumPy 1.26.4 and reproduces 24 predictions within $6\times10^{-15}$ normalized units.

\paragraph{Inference cost per image.}
With fixed weights, we evaluate the original crop alone or together with four copies shifted by $(\pm 2,\pm 2)$ pixels. On all 3,960 crops, combining 1, 5 or 135 predictions yields 48.10\%, 51.98\% and 55.44\% PCK@0.1. Median CPU times over seven individual crops after one warm-up (see Table~\ref{tab:timing} for intermediate settings) are 16.5, 79.5 and 1,880 ms. Using five predictions saves 1.8 seconds per crop at a cost of 3.46 points.

\section{Error analysis}
\label{sec:errors}
\begin{figure*}[t]
\centering
\includegraphics[width=\linewidth]{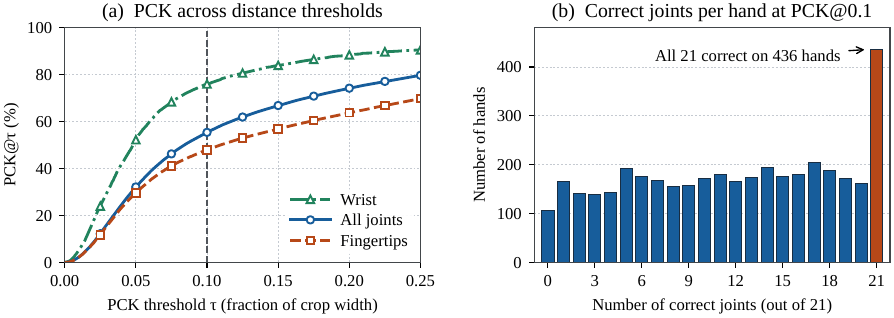}
\caption{\textbf{SpanVote on all 3,960 FreiHAND~\cite{free} test images.} (a) A joint is correct if its distance to the ground truth is at most a fraction $\tau$ of the hand crop width. The dashed vertical line marks the PCK threshold of 0.1, equivalent to 6.4 input pixels. (b) At a threshold of 0.1, each hand contributes to one bar according to how many of its 21 joints are correct.}
\label{fig:errors}
\end{figure*}

\paragraph{Joint accuracy and complete poses.}
Figure~\ref{fig:errors}(a) varies only the evaluation tolerance, keeping predictions fixed. SpanVote achieves 32.18\% PCK@0.05, 55.44\% PCK@0.1 and 74.30\% PCK@0.2. At a threshold of 0.1 the wrist is easier to locate than the fingertips (76.06\% vs.\ 47.96\%).

PCK averages over all 83,160 joints. It cannot distinguish errors concentrated on a few hands from errors spread across many. Figure~\ref{fig:errors}(b) therefore counts correct joints per hand. The median is 12 correct joints. Only 436 hands (11.01\%) have all 21 joints correct, and 107 have none. Feedback scores 54.73\% yet recovers 445 full poses.

\begin{figure}[t]
\centering
\includegraphics[width=\linewidth]{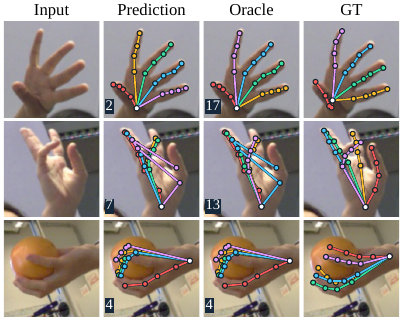}
\caption{\textbf{Oracle finger reassignment on FreiHAND~\cite{free}.} The oracle uses ground truth (GT) to relabel SpanVote's fingers (colors) while keeping joint positions fixed. At PCK@0.1, the gains are 15, 6 and 0 correct joints from top to bottom.}
\label{fig:oracle}
\end{figure}

\paragraph{Finger assignment errors.}
To isolate finger identity errors, we fix the wrist, all joint locations and the order of joints along each finger. Let $C_{fg}$ count how many of these joints on predicted finger $f$ match their counterparts on target finger $g$ at PCK@0.1. For each hand, we test all 120 permutations $\pi\in S_5$, where $\pi(f)$ is the new label for $f$. The gain in correct joints is
\begin{equation}
 G=\max_{\pi\in S_5}\sum_f C_{f,\pi(f)}-\sum_f C_{ff}.
\end{equation}
We call this an oracle because it uses ground truth to select the best assignment. In the first row of Fig.~\ref{fig:oracle}, swapping the index and little fingers and the middle and ring fingers raises the count from 2 to 17. No reassignment helps the last hand.

Relabeling recovers 6,583 joints across 1,798 hands. The resulting upper bound of 63.36\% PCK@0.1 includes chance matches. Reversing finger order when beneficial recovers only 2,044 joints. Allowing independent thumb--little and index--ring swaps recovers 2,614. Even unrestricted reassignment leaves 30,469 errors.

\paragraph{Projected bends.}
To study finger bending, we first separate wrist and palm errors. When the wrist misses, only 29.81\% of 4,740 fingertips are correct. We check palm orientation by the order of the index and little finger bases around the wrist. With a correct wrist but reversed order, 30.11\% of 3,065 tips are correct.

For the remaining fingers, we divide the annotated base-to-tip distance by the projected length along the finger. We classify ratios below 0.8 as bent. Accuracy is 19.44\% (287 of 1,476) for this group and 65.35\% for the other 10,519 tips. Camera angle also affects this ratio.

\paragraph{Local image evidence.}
To test whether the model uses pixels near a joint, we mask a $9\times9$ region on 256 hands. Accuracy at the selected joint falls from 56.64\% with a displaced mask to 42.58\% with the joint covered (Sec.~\ref{sec:controls}).

\paragraph{Dependence on the crop.}
Learned orientation priors can favor particular angles. Rotating the 1,208 reporting poses and their images by $180^\circ$ reduces PCK@0.1 from 61.74\% to 52.73\%, and the number of hands with exchanges increases from 42 to 96.
On 256 random crops (Table~\ref{tab:shift}), we shift the image in one of four cardinal directions, replicate border pixels and undo the shift before scoring. PCK@0.1 falls from 58.78\% to 57.18\%, 53.92\% and 37.69\% at 2, 4 and 8 pixels. The largest shift can remove part of the hand.

\paragraph{Limitations.}
Our byte budget assumes that a hand crop is already available. In practice, a detector must locate the hand and estimate its scale. The translation results suggest that detector errors can affect the final pose even when most of the hand remains visible. The budget also excludes the numerical library and intermediate arrays. A small predictor file alone therefore tells us little about the memory required to run a complete hand tracking system.

\section{Conclusion}
We propose ByteHand for 2D hand pose estimation from a single RGB image. ByteHand reuses filters across rotations and reflections and refines each finger in local bone coordinates. On FreiHAND, it achieves 33.07\% PCK@0.1 in 1,017 bytes and 55.44\% in 16,374 bytes, counting both code and learned parameters. Bent fingers remain difficult to localize even with correct palm orientation.

\par\pagebreak
\clearpage
\maketitlesupplementary
\appendix
\setcounter{figure}{0}
\setcounter{table}{0}
\renewcommand{\thesection}{S\arabic{section}}
\renewcommand{\thefigure}{S\arabic{figure}}
\renewcommand{\thetable}{S\arabic{table}}
\renewcommand{\theHfigure}{supp.\arabic{figure}}
\renewcommand{\theHtable}{supp.\arabic{table}}
\section{The 1 KB model (1,017 bytes)}\label{sec:small}
Algorithm~1 (Fig.~\ref{fig:code}) maps one $64\times64$ RGB image (\texttt{X}) to 21 normalized joint positions. Each of the 640 candidates (five poses, two reflection states and 64 rotations) has one weight shared by all joints.
\begin{figure}[t]
\hrule\smallskip
\begin{Verbatim}[fontsize=\footnotesize]
from numpy import*
def predict(X):
    r,g,b=X.T*1.
    z=exp(r_[.5:64]*1j*pi/32)
    u=outer(r_[3:7],z)
    l,h=gradient(2*(r+b)+3*g)
    t=l*l+h*h
    i,j=int_([8+u.real,8+u.imag])
    f=lambda a:(a.reshape(16,4,16,4)
        .mean((1,3))[i,j])
    v=f(100*(l+1j*h)**2/(t+2500))/z**2
    x=r_[f(100*(t>6400)),
         f(2*(r-g)),v.real,v.imag]
    x=30*tanh((x.T-x.mean(1)).T/30)
    a=array([*(
        b"P4i7PQMQ(P',IPRDMVNTESE?N6J6KZiZ*M6h4"
        b'M@q[FX<N<e:Vr/PJHWD-05BZE/OvTuTlKQN56'
        b'PG)-JlfWpWpTsJ;MZhHM`MM3n7SQSmMKNZHW.'
        b'5WNKrKrfv2ZM?M<YNl6k7h?P4KNCOHNIA2MNM'
        b'6VI3.Q3607U-77jMdVd_ac`kWNMMFM<KQGFD?'
        b'B4@M@D=<<3>J=B:<838Dm-]8OA@J8R-PL\\MdM'
        b'kMSU]VcUjVObXa^_g^JjQkVi]h?I09;?E<M@U'
        b'CLPWY^]fcLQWX^]fcJPSW[]ccGSNYY``eGvmc'
        b'bUXDL<<4T?H8?869RCEA<A4BORCN<N5KL]D[?'
        b'Z9WL1o<iKgXb`]lRUG[>^5aLN@R8U/XJB@G7I'
        b'/MK:C;;<5='
    )])-38
    g=fft.rfft((a[:160,None]//[1,3,9,27]%3-1)
               .reshape(5,-1,8))
    b=g.conj()
    g[:,-4:]*=-1
    h=fft.irfft((fft.rfft(x)[:,:5]
                *r_[b,g]).sum(1),64)
    p=(a[160:]-40).reshape(5,-1,2)@[1,1j]
    p=r_[p,p.conj()]
    w=exp((h-h.max())/(x.std()+1)*0.6
          +(p[:,:1]*z).imag/12)
    y=w@z@p[:,1:]
    return .5+c_[y.real,y.imag]/w.sum()/80
\end{Verbatim}
\hrule
\caption{Five-pose NumPy code with weights learned on FreiHAND~\cite{free}. We reformat the code for readability.}\label{fig:code}
\end{figure}

\par\smallskip\noindent\textbf{Image features.} From red, green and blue (\texttt{r,g,b}) we compute intensity derivatives \texttt{l,h} along both axes and their squared norm \texttt{t}. Function \texttt{f} pools $4\times4$ blocks at indices \texttt{i,j} given by offsets \texttt{u} along 64 unit directions \texttt{z} at radii 3 through 6. We stack edges (magnitude above 80), red--green contrast and complex orientation \texttt{v}. Centering each row and applying a scaled hyperbolic tangent gives \texttt{x}.

\par\smallskip\noindent\textbf{Decoding and inference.} Subtracting 38 from each byte gives \texttt{a}. The first 160 entries each encode four base-three digits. Subtracting one per digit gives five $16\times8$ ternary filters. The other 220 values form pairs centered at 40. Each pose in \texttt{p} stores one complex orientation coefficient and 21 complex positions in units of $1/80$ crop width. We reuse \texttt{g,b} for filter spectra and their conjugates, and \texttt{h} for circular correlations. The weights \texttt{w} combine correlations and orientation biases. Normalizing the weighted sum \texttt{y} gives the pose relative to the crop center.

\par\smallskip\noindent\textbf{Training.} We use Adam~\cite{kingma2015adam} for 24 epochs (batch size 1,024). Initial rates are 0.009 for filters and pose coordinates and 0.025 for the scale on the angular scores. We phase in quantization over epochs 2--12 and evaluate exports every three epochs. We select epoch 12 (seed 44).

\section{Additional controls}\label{sec:controls}
\par\smallskip\noindent\textbf{Shortlist size.} GridFit retains 64, 128, 256 or 512 proposals per transformed image, yielding 60.16, 60.11, 60.00 and 59.91\% selection PCK@0.1, respectively.

\par\smallskip\noindent\textbf{Crop translation.} We sample 256 distinct crops with NumPy~\cite{harris2020array} (seed 2027). We shift the first half horizontally and the rest vertically, alternating signs within each half. We replicate boundary pixels, invert each shift before scoring and keep all labels, even those outside the image (Table~\ref{tab:shift}).
\par\addvspace{\textfloatsep}\noindent\begin{minipage}{\linewidth}\centering
\captionof{table}{\textbf{Crop translation.} SpanVote PCK@0.1 (\%) on the same 256 FreiHAND~\cite{free} crops at each shift.}\label{tab:shift}
\small
\begin{tabular}{@{}lrr@{}}
\toprule
Shift (px) & All joints & Fingertips\\
\midrule
0 &58.78&52.50\\
2 &57.18&50.23\\
4 &53.92&46.88\\
8 &37.69&33.44\\
\bottomrule
\end{tabular}
\end{minipage}
\par\addvspace{\textfloatsep}
\noindent\textbf{Controlled masking.} We balance joint assignments across the 256 crops (seed 7341). A $9\times9$ gray square (RGB 127) covers the assigned joint or, as a control, its reflection through the crop center. For nine overlapping pairs we shift the control 16 pixels horizontally from the target. Target PCK@0.1 is 59.77\% without masking, 56.64\% with the control and 42.58\% with the target covered. Masking the target changes 45 correct predictions to errors and nine errors to correct predictions, a drop of 14.06 points.

\clearpage
\twocolumn[{
\centering
\includegraphics[width=.93\linewidth]{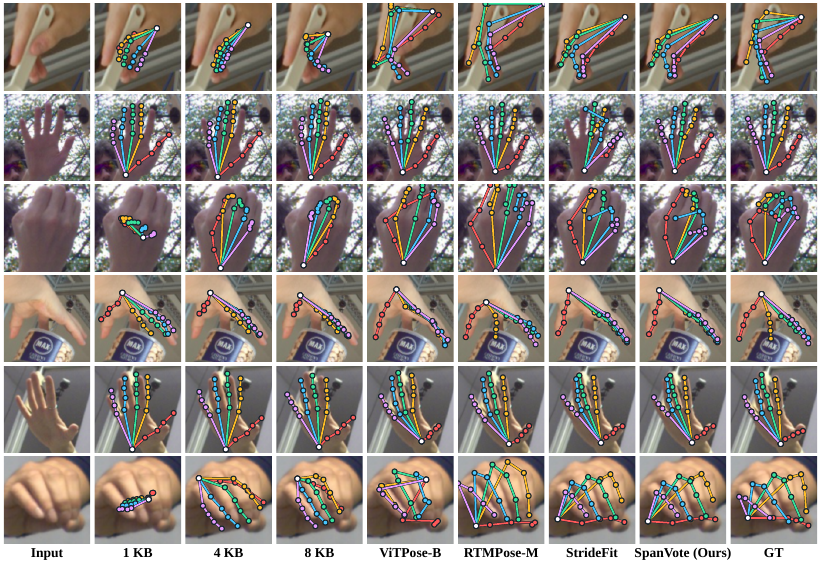}
\captionof{figure}{\textbf{Random samples from FreiHAND v2~\cite{free}.} Each row shows predictions from the same $64\times64$ RGB hand image. We display higher-resolution crops for clarity. GT denotes ground truth. Colors distinguish the five fingers.}\label{fig:random}
\par\vspace{20pt}
}]

\section{Examples and implementation details}\label{sec:examples}
We sample six crops without replacement using NumPy (seed 42). Their zero-based archive indices in Fig.~\ref{fig:random} are 2590, 3061, 1714, 3400, 1737 and 352. Row two motivated the span check. StrideFit, AnchorVote and SpanVote recover 13, 15 and 21 joints, respectively. In row six, StrideFit recovers one more joint than SpanVote.

\par\smallskip\noindent\textbf{Example selection.} SpanVote recovers at least 19 joints and beats all six alternatives at PCK@0.1 on 23 crops. Figure~\ref{fig:qual} shows 3403, 2697, 3415, 2654, 3069 and 1606.

\par\smallskip\noindent\textbf{Comparison protocols.} ViTPose-B~\cite{xu2022vitpose} uses a $192\times192$ resize, vertical padding and flip averaging. With a native $3{:}4$ box expanded by 1.5, PCK@0.1 rises from 64.34\% to 65.39\%. RTMPose-M~\cite{rtm} resizes to $256\times256$ and predicts each axis in 512 bins. We divide peak indices by 512.

\par\smallskip\noindent\textbf{Filter training.} For joint error $e$ in crop widths, we score each joint by $\sigma((0.1-e)/0.025)$, where $\sigma$ is the logistic sigmoid. Let $h$ and $t$ average these scores over the 20 non-wrist joints and five fingertips, respectively. We set $o=1$ if the thumb and little finger bases are correctly ordered across the wrist-to-middle-finger axis and $o=0$ otherwise. We apply softmax to the rewards $12h+4t+2o$ across proposals. We fit the angular responses at temperature four to this distribution using cross-entropy with weight 0.03 and Adam with initial step size 0.006, batches of 128 and cosine decay.

\par\addvspace{\textfloatsep}\noindent\begin{minipage}{\linewidth}\centering
\captionof{table}{\textbf{Accuracy and latency per image.} PCK@0.1 (\%) on 256 FreiHAND~\cite{free} crops. The last two rows report StrideFit and SpanVote. Times are medians over seven crops after one warm-up.}\label{tab:timing}
\small
\begin{tabular}{@{}rrrr@{}}
\toprule
Predictions & All joints & Tips & CPU (ms)\\
\midrule
1 &51.41&45.47&16.5\\
5 &54.69&47.73&79.5\\
15 &56.72&50.16&235.8\\
45 &57.94&51.41&698.7\\
90 &58.35&51.33&1,253.0\\
135 &58.78&52.50&1,879.7\\
\bottomrule
\end{tabular}
\end{minipage}
\par\addvspace{\textfloatsep}
\noindent\textbf{Inference cost.} Table~\ref{tab:timing} uses the crops in Table~\ref{tab:shift}. Rows 1--3 use part of the first pass. The third pass adds 0.43 points and 627\,ms per crop.

\clearpage
\twocolumn[{
\captionof{table}{\textbf{ByteHand variants.} Angles count rotations per pose. See Table~\ref{tab:main} for FreiHAND~\cite{free} and COCO-WholeBody~\cite{whole} results.}\label{tab:variants}
\centering
\small
\begin{tabular*}{\linewidth}{@{\extracolsep{\fill}}lrrrrl@{}}
\toprule
Method & Byte & Poses & Angles & Predictions & How a prediction is formed\\
\midrule
Rotated pose &256&1&Continuous&1& Rotate and scale one pose\\
Reflected pose &503&1&32&1& Average rotated and reflected copies\\
Five poses &1,017&5&64&1& Match four rings with eight filter samples per ring\\
Pose bank &2,026&15&64&1& Increase to twelve filter samples per ring\\
Ring bank (34) &4,070&34&64&15& Fuse predictions across scales and translations\\
Ring bank (61) &8,064&61&64&25& Add inner rings and rotated crops\\
\midrule
GridFit &16,305&71&32&45& Reweight fingers and correct individual joints\\
Feedback &16,315&71&32&90& Revisit the same grid and retain the last pass\\
StrideFit &16,381&71&32&90& Change the grid and retain both passes\\
\midrule
Agreement &16,329&71&32&90& Reward agreement across transformed images\\
Quadratic penalty &16,340&71&32&135& Penalize squared distance to the second pose\\
AnchorVote &16,352&71&32&135& Start the final vote near the second pose\\
\textbf{SpanVote (Ours)} &16,374&71&32&135& Restore the first pose if the outer tips collapse\\
\bottomrule
\end{tabular*}
\par\vspace{20pt}
}]

\section{ByteHand variants and the span check}\label{sec:variants}
\noindent\begin{minipage}{\linewidth}
\centering
\includegraphics[width=.96\linewidth]{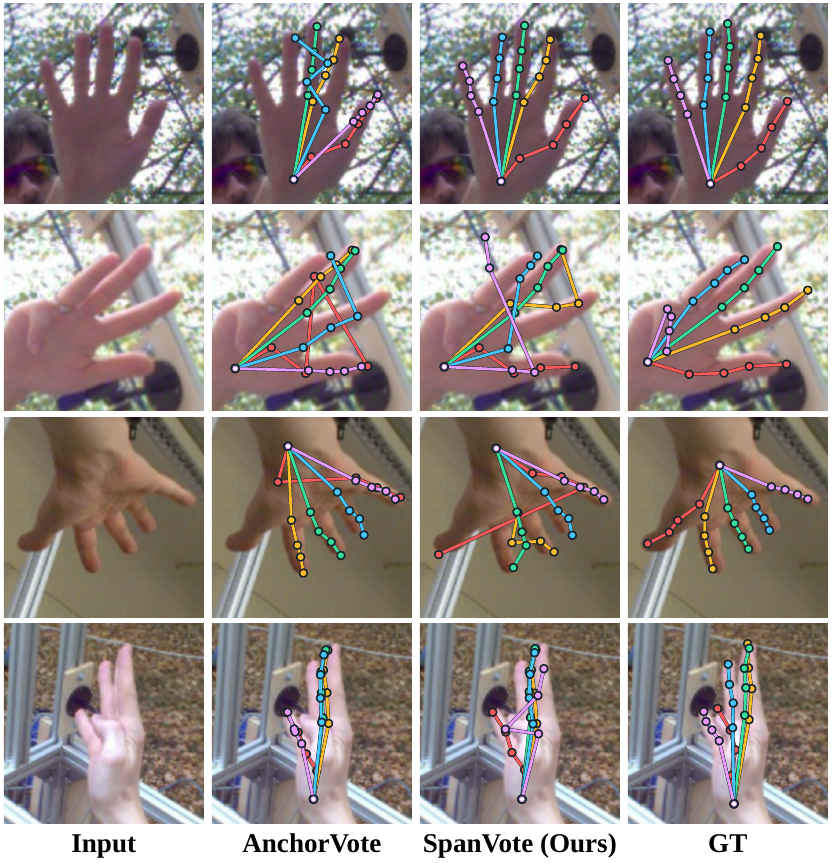}
\captionof{figure}{\textbf{Fingertip span check on FreiHAND~\cite{free}.} The rows show the two largest gains and losses among 13 affected hands. Correct joint counts change from 15 to 21, 8 to 13, 16 to 13 and 21 to 18 at PCK@0.1. In row three the span improves from 1.8 to 55.7 pixels (GT 53.2) despite the loss of three correct joints.}\label{fig:span}
\end{minipage}\par

\par\smallskip\noindent\textbf{Span threshold.} We test 20 cutoffs on 8,192 training poses for each measure of thumb--little tip separation (absolute, relative to the first span or relative to the index--little base distance). We prioritize open hands, requiring a span of at least half the crop width and a wrist-to-tip distance of at least 90\% of chain length for each non-thumb finger. The 4\% rule triggers on three selection crops and no other validation crops.

\par\smallskip\noindent\textbf{Rotated pose.} Edge counts on a $3\times3$ grid predict a vector. Its angle rotates the pose and its length $r$ sets the scale $r/(r+6)$.

\par\smallskip\noindent\textbf{Reflected pose.} We pool edge density and green minus red into a $16\times16$ map. A filter samples seven rings in eight directions. A softmax combines 32 rotations of the pose and its reflection.

\par\smallskip\noindent\textbf{Five poses and Pose bank.} Pose bank expands Algorithm~1 from five to 15 poses and from eight to twelve samples per ring. Both average whole poses.

\par\smallskip\noindent\textbf{Ring banks.} The 34-pose bank combines scales 1, 0.94 and 1.06 with the center and four diagonal offsets of two pixels per axis. The 61-pose bank adds radii 1 and 2 and complex multipliers $1\pm0.1\mathrm{i}$ at each offset. Both fuse joints with Gaussian precisions 10, 40 and 90.

\par\smallskip\noindent\textbf{GridFit, Feedback and StrideFit.} GridFit fuses 45 poses, each estimated from 128 proposals. Feedback repeats the grid, initializing refinement halfway between the local mean and the first consensus. Only the second pass votes. StrideFit increases the diagonal offsets from two to three pixels in the second pass and retains all 90 predictions.

\par\smallskip\noindent\textbf{Final voting rules (Table~\ref{tab:views}).} For joint $j$ in transformed image $v$, $Z_{vj}$ is its position in the input frame, $q_{vj}$ its learned score and $A_{vj}$ its agreement with other predictions (Sec.~\ref{sec:fusion}). Let $r$ be the preceding consensus, $\nu$ the mean pose and $I_v$ an indicator for $v>45$. Agreement starts at $1.43\nu-0.43r$ and uses $0.71q_{vj}+0.91I_v+0.19A_{vj}$ in Eq.~\eqref{eq:fuse}. Quadratic penalty adds a third pass, starts at $0.56\nu+0.44r$ and uses $0.69q_{vj}+0.38I_v-6.59|Z_{vj}-r_j|^2$. Both fits penalize the worst joint on open hands. AnchorVote drops this extra loss and caps the squared distance at 0.04. SpanVote adds the span check in Sec.~\ref{sec:fusion}.

\clearpage
\twocolumn[{
\centering
\captionof{table}{\textbf{FreiHAND~\cite{free} PCK@0.1 (\%) by baseline family.} Each column gives a source budget in bytes. Within each family, we select the model with the highest validation PCK@0.1 under that budget and report its test score. Bold marks the baseline selected across families for Table~\ref{tab:matched}. A dash indicates that no candidate fits.}\label{tab:families}
\small
\begin{tabular*}{\linewidth}{@{\extracolsep{\fill}}lrrrrrrr@{}}
\toprule
Method & 256 & 512 & 1,024 & 2,048 & 4,096 & 8,192 & 16,384\\
\midrule
Mean & \textbf{10.66} & 10.66 & 10.66 & 10.66 & 10.66 & 10.66 & 10.66\\
Linear & --- & 11.35 & 12.69 & 12.69 & 13.05 & 13.05 & 13.19\\
PCA & --- & \textbf{12.00} & 12.59 & 13.08 & 13.09 & 13.15 & 13.15\\
Random & --- & 10.90 & 12.39 & 12.55 & 12.87 & 12.87 & 12.87\\
\midrule
MLP & --- & 10.68 & \textbf{13.54} & \textbf{15.66} & \textbf{16.75} & \textbf{17.10} & \textbf{18.62}\\
CNN & --- & --- & --- & 13.11 & 13.11 & 14.54 & 16.78\\
Binary & --- & 10.94 & 11.49 & 11.87 & 12.86 & 13.45 & 14.81\\
Ternary & --- & 10.58 & 12.86 & 13.49 & 14.40 & 15.38 & 15.96\\
\bottomrule
\end{tabular*}
\par\vspace{20pt}
}]

\section{Training objectives}\label{sec:losses}
For joint error $e$ in crop widths, let $m_s(e)=\sigma((e-0.1)/s)$ be a soft miss at PCK@0.1. Here $\sigma$ is the logistic sigmoid and $s$ controls the transition width. Let $J_s$ and $T_s$ average $m_s$ over all joints and over fingertips, respectively, and let $D$ be the mean error over all joints. These objectives apply to the 16~KB model.

\par\smallskip\noindent\textbf{Angular filters.}
We supervise both the predicted coordinates and the ranking of rotated poses. Let $H$ be the cross-entropy from the target distribution in Sec.~\ref{sec:examples} to the softmax of angular responses divided by four. We minimize
\begin{equation}
\mathcal L_{\rm filter}=J_{0.020}+0.45T_{0.020}+0.2D+0.03H.
\end{equation}

\par\smallskip\noindent\textbf{Joint calibration.}
The base loss $\mathcal L$ in Eq.~\eqref{eq:calibration} uses $s=0.016$ and weights the additional fingertip term by 0.5. GridFit adds $0.2T_{0.018}$ for every hand and $0.5J_{0.018}$ for a subset defined by palm orientation. Let $a$ and $b$ be complex vectors from the annotated wrist to the index and little finger bases, respectively. We include hands with $\operatorname{Im}(ab^\ast)\operatorname{Re}(a+b)>0$, where $b^\ast$ denotes complex conjugation of $b$.

\par\smallskip\noindent\textbf{Local refinement.}
We apply $\mathcal L$ to the corrected pose and add 0.22 times $\mathcal L$ on the initial pose. To limit code magnitudes, we add $1.2\times10^{-5}$ times the sum of the mean squared entries of each trainable parameter array.

\par\smallskip\noindent\textbf{Final vote.}
We fix all 135 predictions per crop and fit the four coefficients of AnchorVote by minimizing
\begin{equation}
\mathcal L_{\rm vote}=J_{0.014}+0.25T_{0.014}+0.15\mathcal L.
\end{equation}
The last term scales the full loss in Eq.~\eqref{eq:calibration}, so the pair penalty still discourages fingertip exchanges. We use batches of 256 and cosine decay over six epochs. SpanVote keeps the fitted coefficients and selects its span threshold separately (Sec.~\ref{sec:variants}).

\newpage
\section{Baselines under a byte budget}\label{sec:baselines}
We train all eight families on 117,216 FreiHAND crops. Except for Mean, each uses $\max(R-G,0)/32$, where $R$ and $G$ are cell averages of red and green on an $8\times8$ grid unless specified otherwise. Table~\ref{tab:families} reports test accuracy.

\par\smallskip\noindent\textbf{Mean and Linear.}
Mean stores the average training pose to the nearest hundredth of the crop width. Linear fits 42 coordinates by ridge regression on grids with 1, 2, 4, 8 or 16 cells per side. We center inputs and targets and increase the feature Gram matrix diagonal by 10\% before fitting.

\par\smallskip\noindent\textbf{PCA and Random.}
We factor the linear weights using principal component analysis (PCA) of training poses and store both factors. Random applies a fixed Gaussian projection to the input before ridge regression and regenerates it from seed 42 at inference. We test projection dimensions 1, 2, 4, 8, 16, 32 and 42.

\par\smallskip\noindent\textbf{MLP and CNN.}
The multilayer perceptron (MLP) uses one hidden layer with widths doubling from 1 to 128. The convolutional neural network (CNN) uses 1, 2, 4 or 8 unpadded $3\times3$ filters. Both use a rectified linear activation and a linear readout to 42 coordinates. We quantize each weight matrix with a separate scale after training.

\par\smallskip\noindent\textbf{Binary and Ternary.}
These MLPs quantize both weight matrices with straight-through gradients. For mean absolute weight $u$ per matrix, Binary maps weights to $\pm u$ by sign. Ternary rounds to the nearest of $\{-1.5u,0,1.5u\}$. Each symbol packs six binary or four ternary weights. We test widths 4, 8, 16, 24, 32, 64, 128, 256 and 512 for both models. Only Binary fits 768 units within 16~KB.

\par\smallskip\noindent\textbf{Neural training.}
We minimize mean squared coordinate error with AdamW for 15 epochs (seed 42, initial rate 0.003). MLP and CNN use batches of 512. Binary and Ternary use batches of 1,024 and cosine decay. At equal validation PCK@0.1, we select the smaller exported file, counting both decoder and weights.

\end{document}